\documentclass{article}

\usepackage{arxiv}

\usepackage[utf8]{inputenc}
\usepackage[T1]{fontenc}
\usepackage{hyperref}
\usepackage{url}
\usepackage{booktabs}
\usepackage{amsmath,amssymb}
\usepackage{algorithm}
\usepackage{algpseudocode}
\usepackage{amsfonts}
\usepackage{nicefrac}
\usepackage{microtype}
\usepackage{graphicx}
\usepackage{natbib}
\usepackage{doi}
\usepackage{longtable}
\usepackage{array}

\title{Taxonomy-Augmented Synthetic Training Improves Dense Candidate-Job Retrieval: An ESCO Fine-Tuning Study with Multi-Judge LLM Evaluation}

\author{
Sai Yashwant \\
Technology Product Leader, Data Science and AI \\
ManpowerGroup Services India Pvt.\ Ltd. \\
\texttt{sai.yashwant@manpowergroup.com}
\And
Siddhartha Jain \\
Senior Gen AI Specialist \\
ManpowerGroup Services India Pvt.\ Ltd. \\
\texttt{siddhartha.jain@manpowergroup.com}
\And
Lori Srivastava \\
Senior Data Scientist \\
ManpowerGroup Services India Pvt.\ Ltd. \\
\texttt{lori.srivastava@manpowergroup.com}
\And
Samaroha Chatterjee \\
Data Scientist \\
ManpowerGroup Services India Pvt.\ Ltd. \\
\texttt{samaroha.chatterjee@manpowergroup.com}
\And
Shubham \\
Data Scientist \\
ManpowerGroup Services India Pvt.\ Ltd. \\
\texttt{shubham.kumar@manpowergroup.com}
}

\renewcommand{\shorttitle}{Taxonomy-Augmented Synthetic Training for Dense Candidate-Job Retrieval}
\renewcommand{\headeright}{}
\renewcommand{\undertitle}{}

\hypersetup{
pdftitle={Taxonomy-Augmented Synthetic Training Improves Dense Candidate-Job Retrieval: An ESCO Fine-Tuning Study with Multi-Judge LLM Evaluation},
pdfsubject={cs.IR, cs.CL},
pdfauthor={Sai Yashwant, Siddhartha Jain, Lori Srivastava, Samaroha Chatterjee, Shubham},
pdfkeywords={Candidate-Job Matching, Dense Retrieval, Contrastive Fine-Tuning, ESCO Taxonomy, LLM-as-Judge, Embedding Models},
}
\date{}
\begin{document}
\maketitle
\begin{abstract}
We compare ESCO-augmented Cached-MNRL fine-tuning with the Source encoder
from our companion study on semantic candidate-job matching
\citep{semantic2026matching}. Source is that study's iteration-3 MNRL
EmbeddingGemma checkpoint, trained on 110,483 North American
applicant-tracking positives. We append 100,000 synthetic job-resume
positives generated by GPT-5-mini (temperature $0$) from sampled ESCO
occupation and skill attributes and filtered by six rule-based quality
gates, yielding 200,099 training pairs. Starting from the released
EmbeddingGemma-300M weights rather than the Source checkpoint, we train
with the same Cached Multiple Negatives Ranking Loss family for three
epochs (37,518 steps). On 2,315 Portugal job descriptions, we compare the
released base model (Base), Source, and the ESCO-augmented model under
cosine Top-20 vector retrieval in Azure Cosmos DB; five LLM judges score
every retrieved candidate on a 1--5 rubric. The ESCO-augmented model
outperforms Source: it wins 45.4\% to 51.8\% of jobs per judge and 1,121
jobs (48.4\%) under a three-of-five majority vote, and its mean relevance
over the top 20 exceeds Source by 0.06 to 0.12 points and Base by 0.14 to
0.18. Pairwise judge agreement on the winning encoder ranges from 62.7\%
to 71.0\% (Fleiss' $\kappa = 0.49$). No human relevance labels were
available, and Source and ESCO also differ in resume location filtering,
training steps, and index provenance, so the gain cannot be attributed to
the synthetic pairs alone. Metrics use a corrected nearest-first Top-20
order, although judges saw pre-correction ranks. GPT-5-mini both generated
the synthetic pairs and served as a judge, yet it shows a smaller
ESCO--Source lead (0.06; 45.4\% wins) than the other four judges
(0.10--0.12; 45.7\%--51.8\% wins).
\end{abstract}

\section{Introduction}
\label{sec:intro}

Staffing organizations match incoming job orders against large candidate pools, and the first stage of that match is a retrieval problem: given a job description, return a short list of candidates for a recruiter to review. In \citet{semantic2026matching} we described a hybrid retrieval pipeline for this task and a domain fine-tuning recipe for EmbeddingGemma \citep{embeddinggemma2025} based on Cached Multiple Negatives Ranking Loss (MNRL). That companion paper supplies the Source arm of the present study: its preferred iteration-3 Cached-MNRL checkpoint (\texttt{mnrl\_iterate\_3\_}) was trained on North American (NA) applicant-tracking positives (110,483 pairs on the model card) and is the fine-tuned baseline against which we compare. The present paper keeps the same loss family and encoder family, appends ESCO-based synthetic training pairs to that NA corpus, trains a new run from released EmbeddingGemma-300M weights (not continued from the Source checkpoint), and asks whether the ESCO-augmented model outperforms Source on Portugal vector-only retrieval under five LLM judges.

Two properties of the Source training set motivate the ESCO augmentation. Its occupations follow the mix of roles requested by clients in one region, and its positives are applicant-tracking outcomes, which depend on process events as well as on fit. ESCO, the European classification of skills, competences, qualifications and occupations \citep{levrang2014esco,esco2024}, describes about 3,000 occupations with linked skills in 28 languages. We built a file of synthetic positive job-resume pairs around ESCO and appended it to the NA training split used for Source, which raised the training set to 200,099 pairs. The loss and the optimizer settings match those recorded for Source.

We evaluate whether ESCO-augmented fine-tuning outperforms Source in a market outside the NA training region. We use 2,315 structured job descriptions from Portugal and a Portugal candidate partition in Azure Cosmos DB. Three encoders are compared under vector-only cosine search with a cut-off of 20: the released EmbeddingGemma-300M (Base), the Source MNRL model from \citet{semantic2026matching}, and the ESCO-augmented model (ESCO). Besides the synthetic pairs, Source and ESCO also differ in resume location filtering, optimizer step count, and whether candidate vectors come from the production index or a re-embedded experiment container, so any ESCO-Source gap cannot be read as a pure data effect. No recruiter relevance labels exist for these jobs. Relevance is therefore scored by five LLM judges from four developers (OpenAI, Moonshot AI, Meta, and Mistral AI), and each judge rates every retrieved candidate on a 1-5 rubric without being told which encoder retrieved it. One of those judges is GPT-5-mini, which also generated the synthetic training pairs. Reported $\mathrm{mean@}k$ and nDCG use a corrected nearest-first Top-20 order after an erroneous client re-sort; the rank field shown in the judge prompt was not corrected.

(1)~We record the reported ESCO-augmented training run under the MNRL recipe of \citet{semantic2026matching}: data assembly, initialization from released EmbeddingGemma weights, loss, hyperparameters, and the logged training and validation losses. (2)~We specify the judging protocol in full, including both prompts, the rubric, batching, caching, aggregation metrics, and the per-job win rule. (3)~We report per-judge and consensus evidence that the ESCO-augmented model outperforms Source on 2,315 Portugal jobs, with paired bootstrap intervals and inter-judge agreement statistics. (4)~We document the synthetic-pair pipeline and state the non-data differences between arms that confound a pure ESCO-data interpretation.

Across all five judges, ESCO outperforms Source: it has the highest mean relevance at cut-offs 5, 10, and 20 and wins 45.4\% to 51.8\% of jobs per judge. Its mean relevance over the top 20 exceeds Source by 0.06 to 0.12 rubric points and Base by 0.14 to 0.18. Judges agree on the winning arm for 62.7\% to 71.0\% of jobs, and 573 jobs (24.8\%) have no judge selecting ESCO.

\section{Literature Survey}
\label{sec:literature}

\subsection{Dense Retrieval for Candidate-Job Matching}
\label{sec:lit-dense}

Person-job fit models learn a joint representation of a job posting and a resume and predict a match label from historical recruitment outcomes \citep{qin2018apjfnn,zhu2018person}. Such pair classifiers score one job-resume pair at a time, which is too slow for a first-stage search over an index with tens of thousands of candidates. Dense retrieval handles the first stage with a bi-encoder: text is mapped to vectors, and relevance is approximated by an inner product or cosine \citep{karpukhin2020dense,reimers2019sentence}. Candidate vectors are computed offline, and a job query is answered by approximate nearest-neighbor search \citep{manning2008ir}.

Cross-encoders \citep{nogueira2019passage} and late-interaction models such as ColBERT \citep{khattab2020colbert} score query and document tokens jointly and usually rank more accurately, at a higher cost per pair. Production systems therefore place them after a first-stage retriever. Lexical scoring with BM25 \citep{robertson2009probabilistic} complements dense vectors on short credential tokens, and Reciprocal Rank Fusion \citep{cormack2009reciprocal} merges the two ranked lists. Azure Cosmos DB exposes vector distance and full-text scoring in one query \citep{azurecosmosvector}, and \citet{semantic2026matching} described a hybrid pipeline for staffing built on it. The present study isolates the dense component and evaluates vector-only retrieval.

General-purpose encoders are compared on MTEB \citep{wang2023mteb}, which has no job-resume retrieval task. E5 \citep{ni2022e5} showed that weakly supervised contrastive pre-training on large text-pair collections transfers across tasks. EmbeddingGemma \citep{embeddinggemma2025} is an open-weights encoder with about 300M parameters, 768-dimensional output, and task prompts for queries and documents in Sentence-Transformers. Its size keeps the cost of re-embedding a candidate index low, which matters here because two of the three arms in Section~\ref{sec:method-portugal} required a full re-embedding of the Portugal candidates.

\subsection{Multiple Negatives Ranking Loss}
\label{sec:lit-mnrl}

MNRL \citep{henderson2017efficient} trains on positive pairs and treats the other positives in a batch as negatives. The same objective is known as InfoNCE \citep{oord2018representation} and is the standard bi-encoder loss in Sentence-BERT-style training \citep{reimers2019sentence} and in Dense Passage Retrieval \citep{karpukhin2020dense}. The number of negatives per anchor equals the batch size minus one, so batch size sets the difficulty of the ranking task; \citet{karpukhin2020dense} report higher top-$k$ accuracy as the number of in-batch negatives grows.

\citet{gao2021scaling} decouple batch size from GPU memory with gradient caching. Embeddings are first computed in small chunks without a computation graph, the loss gradient with respect to each embedding is stored, and a second chunked pass backpropagates those gradients through the encoder. Sentence-Transformers implements this as \texttt{CachedMultipleNegativesRankingLoss}. Hard-negative mining, for example ANCE \citep{xiong2021ance}, adds retrieved near-misses to the negative pool; our runs use in-batch negatives only.

In \citet{semantic2026matching} we compared Cached MNRL with a second-stage AnglE/CoSENT objective \citep{li2023angle} trained on graded applicant-tracking weights and retained MNRL alone as the domain adaptation recipe. The same loss is used here. The two fine-tuned arms in our evaluation therefore share an objective, and Section~\ref{sec:method-finetune} lists the settings on which they differ.

\subsection{ESCO in Job-Market Language Processing}
\label{sec:lit-esco}

ESCO is the European Commission's multilingual classification of occupations, skills and competences, and qualifications \citep{levrang2014esco,esco2024}. It lists about 3,000 occupations and about 13,900 skills, links each occupation to its essential and optional skills, maps occupations to ISCO-08 groups, and publishes preferred and alternative labels in 28 languages, Portuguese included. The occupation records also carry free-text descriptions, which makes the taxonomy usable as a text source and not only as a label space. \citet{levrang2014esco} present the classification as an interoperability layer for European job matching, and the portal publishes versioned releases so that a corpus built on one release can name its snapshot.

Job-market language models use ESCO as supervision or as an evaluation target. JobBERT \citep{decorte2021jobbert} learns job-title representations from the skills that co-occur with a title and is evaluated on title normalization against ESCO occupations. ESCOXLM-R \citep{zhang2023escoxlmr} continues the pre-training of XLM-R on ESCO concepts in many languages with a taxonomy-relation objective and reports gains on nine job-market datasets. Skill identification in job text predates these encoders: \citet{bhola2020skill} frame skill prediction from job descriptions as extreme multi-label classification over a fixed skill vocabulary, and \citet{shalaby2018work2vec} learn entity representations directly from job postings. More recently, \citet{clavie2023large} match extracted skill mentions to ESCO entries with large language models in a zero-shot setting. These systems consume job text and map it onto the taxonomy; our pipeline runs in the opposite direction and renders taxonomy entries into job and resume text.

\subsection{Synthetic Training Data for Dense Retrieval}
\label{sec:lit-synth}

Dense retrievers need relevance pairs, and labeled pairs are scarce outside a few benchmark domains. One response is weak supervision at scale: E5 \citep{ni2022e5} trains on about 270 million text pairs harvested from web co-occurrence structures. A second response generates training data with large language models. InPars \citep{bonifacio2022inpars} and Promptagator \citep{dai2023promptagator} prompt an LLM to write queries for existing documents and train the retriever on the resulting pairs, with Promptagator showing that eight in-domain examples suffice to steer the generator. \citet{wang2024improving} go further and generate both sides of each pair across task types and languages. In the job domain, \citet{decorte2023extreme} generate synthetic job-ad sentences for ESCO skills and train a contrastive skill matcher on them.

Our pipeline combines the two: structured prompts carry ESCO content (occupation, skills, description) into a generation model, and rule-based gates bound the output to the catalogue vocabulary and the section schema. Both sides of each synthetic positive are rendered from one ESCO occupation, and the pairs are appended to real applicant-tracking positives for a candidate-job bi-encoder. Section~\ref{sec:method-esco} gives the construction.

\subsection{LLM-as-Judge Evaluation}
\label{sec:lit-judge}

Information retrieval test collections rely on human relevance assessors, and assessors disagree. \citet{voorhees2000variations} found that system rankings stayed stable across assessor sets despite substantial disagreement on individual documents. LLMs are now used as assessors: \citet{faggioli2023perspectives} lay out a spectrum from human-only to fully automatic judgment together with its risks, and \citet{thomas2024large} report that LLM labels predicted searcher preferences about as accurately as trained human labellers in a web search setting.

For generated text, G-Eval \citep{liu2023geval} scores outputs against a rubric, and \citet{zheng2023judging} study pairwise and single-answer grading by LLM judges and document position bias, verbosity bias, and limited grading of reasoning. \citet{wang2023notfair} show that the order in which candidates appear in a comparison prompt can change the outcome. \citet{verga2024replacing} replace one large judge with a panel of smaller models from different families and report lower intra-model bias at lower cost.

Three choices in our protocol follow from these findings. Each candidate receives an absolute rubric score, so no prompt asks for a comparison between retrieval arms. Five models score the same shortlists independently, and results are reported per judge and under a majority rule. Graded scores are aggregated with mean relevance at cut-offs 5, 10, and 20 and with nDCG \citep{jarvelin2002ndcg}.

\section{Methodology}
\label{sec:methodology}

\subsection{ESCO-Based Synthetic Data Generation}
\label{sec:method-esco}

The synthetic pairs were produced from the ESCO occupation catalogue in three stages. A sampling layer selects an occupation and the attributes of one pair (title form, seniority, location, completeness, skill subset). A generation layer renders the job text and the resume text from structured JD and CV prompts filled with those attributes and sent to a generation model through its API. A validation layer applies six rule-based gates and keeps only the pairs that pass. Every sampling decision is seeded, so the attribute sequence for each occupation can be regenerated. Each layer is detailed below, followed by the operations the iteration-5 notebook applied to the delivered file.

\subsubsection{ESCO Inputs}
\label{sec:method-esco-inputs}

Occupation data were collected from the ESCO portal (v1.2, English labels) \citep{esco2024}. The portal's search endpoint caps pagination at a low offset, so the collector walked the ISCO-08 hierarchy: it listed the taxonomy groups, resolved the occupation URIs under each group, and fetched every occupation record. This returned 2,943 occupations, each with its preferred label, alternative labels, occupation code, description, and lists of linked essential and optional skills. Occupations in ISCO major group 0 (armed forces) were excluded, which left 2,922. All occupation titles, codes, and skill strings in the corpus come from these records.

\subsubsection{Structured Prompts}
\label{sec:method-esco-prompts}

Two structured prompts define the output format, one for the job side and one for the resume side. The JD prompt requires eleven bracketed sections in fixed order: \texttt{[JOB IDENTIFICATION]}, \texttt{[SKILLS]}, \texttt{[REQUIREMENTS]}, \texttt{[TOOLS / TECHNOLOGIES]}, \texttt{[RESPONSIBILITIES]}, \texttt{[ROLE OVERVIEW]}, \texttt{[LOCATION \& WORK SETUP]}, \texttt{[PHYSICAL REQUIREMENTS]}, \texttt{[EDUCATION \& CERTIFICATIONS]}, \texttt{[COMPENSATION \& BENEFITS]}, and \texttt{[ADDITIONAL SIGNALS]}. The CV prompt requires ten: \texttt{[PROFESSIONAL PROFILE]}, \texttt{[SKILLS]}, \texttt{[INDUSTRY EXPERIENCE]}, \texttt{[TOOLS / TECHNOLOGIES]}, \texttt{[WORK HISTORY]}, \texttt{[LEADERSHIP \& MANAGEMENT]}, \texttt{[EDUCATION]}, \texttt{[CERTIFICATIONS]}, \texttt{[LANGUAGES]}, and \texttt{[ADDITIONAL SIGNALS]}. These are the headers used by the NA applicant-tracking corpus, so synthetic and real rows share one layout.

Each prompt is an extraction schema with two parts. Direct fields are copied as stated in the input. For the JD these are the title, location, employment type, salary, education and certification requirements, hard and soft skills, responsibilities, benefits, physical requirements, tools and software, and remote policy. For the CV they are the education entries (degree, institution, year, grade), the work-history entries (title, employer, start and end dates, responsibilities), skills grouped by category, certifications, languages with proficiency, and the profile summary. Inferred fields are derived under written rules: job family from title and responsibilities; seniority from title keywords and years of experience (entry 0-2, associate 2-4, mid 4-8, senior 8 and above, then lead, manager, director, executive); total experience as the sum of employment periods rounded to 0.5 year; hard skills, tools, and methodologies from the skill and responsibility text; education level on a five-step scale from high school to doctorate; management experience with a team-size band; industry; and career stability from average tenure. The JD prompt adds must-have and nice-to-have lists built from requirement cues (``must have'', ``required'', ``essential'' against ``preferred'', ``a plus'', ``desired''), a physical-demand level, a safety-critical flag, and a remote-status flag.

Three groups of rules close each prompt. Normalisation rules write dates as month and year, map degree names to the common scale, and merge skill synonyms (``MS Excel'' and ``Excel'' become one skill). Anti-fabrication rules set a missing string to null or empty, a missing list to an empty array, and forbid any skill, degree, employer, or date that the input does not state. A self-correction pass checks that required fields are present, that the current role equals the latest work entry, that seniority agrees with years and management flags, that tools are a subset of hard skills, and that the output is the JSON object alone. The rendered sections map onto this schema: \texttt{[SKILLS]} holds listed and inferred hard skills, \texttt{[WORK HISTORY]} the work entries, \texttt{[LEADERSHIP \& MANAGEMENT]} the management fields, and \texttt{[ADDITIONAL SIGNALS]} career stability, availability, management flag, and team size. In synthetic generation the prompt input is the ESCO attribute block described next, so the direct fields are filled from the supplied attributes and the personal-information block of the CV schema (name, phone, email) stays null.

Each prompt receives the sampled attributes as structured fields: the occupation title (preferred or alternative label), the ESCO code, the description, the sampled essential and optional skills, the seniority band with its year range, the location label, and the completeness form. The prompts carry four content rules. Skill content must come from the supplied ESCO skills; the resume must cover the required share of the job's essential skills; the resume must omit name, gender, pronouns, age, date of birth, nationality, photo, and marital status; and the employer field must read \texttt{Confidential employer}. A field absent from the input is written as \texttt{Not specified}. Generation was run through the GPT-5-mini API with temperature $0$ and a completion limit of 4,096 tokens.

\subsubsection{Pair Sampling}
\label{sec:method-esco-sampling}

The attributes of each pair are sampled under fixed rules before the prompts are filled.

\begin{itemize}
\setlength{\itemsep}{1pt}
\item \textbf{Seniority.} Junior, mid, and senior are cycled in turn across the rows of one occupation. The year ranges used for sampling are $[1.0, 3.0]$ for junior, $[3.5, 7.0]$ for mid, and $[7.5, 15.0]$ for senior. These three bands are the only seniority values written into the generation attributes; the finer entry/associate/lead/manager scale in the CV prompt's inference rules is unused for synthetic rows. The resume lists one to four prior roles whose durations sum to the sampled total.
\item \textbf{Job title.} Even-numbered rows of an occupation use the preferred label and odd-numbered rows an alternative label, so each form covers half of the rows.
\item \textbf{Completeness.} Job texts take one of three forms. Full texts fill all sections; sparse texts keep the title, two to three skill lines, and the overview fields; title-only texts keep the title, seniority, and location. The remaining sections in the shorter forms read \texttt{Not specified}.
\item \textbf{Skills.} Each pair samples $k$ essential skills with $5 \le k \le 10$ and one to three optional skills. The resume covers at least
\begin{equation}
c_{\min} = \lceil 0.7\,k \rceil
\label{eq:coverage}
\end{equation}
of the sampled essential skills. A skill mention uses the exact ESCO preferred label with probability 0.2, under a cap of 30\% exact labels per text; the other mentions are paraphrases.
\item \textbf{Location.} The \texttt{Location:} line rotates over eight city labels (London, Lyon, Milan, Madrid, Lisbon, Warsaw, Chicago, Toronto). Job and resume share a country with probability 0.8; otherwise the resume draws another label from the list.
\end{itemize}

The random state for a row is derived from an MD5 hash of the run identifier, the occupation identifier, and the row index, so the attribute sequence of every occupation is fixed by the seed.

\subsubsection{Quality Gates}
\label{sec:method-esco-gates}

Each batch generates 25\% more candidate pairs than its target and keeps a pair only if it passes six checks.
\begin{enumerate}
\setlength{\itemsep}{1pt}
\item \textbf{Catalogue membership.} The occupation, its code, and every skill string in the pair exist in the ESCO records.
\item \textbf{Coverage.} The resume names at least $c_{\min}$ of the sampled essential skills, Equation~\eqref{eq:coverage}.
\item \textbf{Copy check.} Job and resume share no word sequence longer than eight words. The check runs per content line and skips fixed field labels such as \texttt{Seniority level:}, which match by construction.
\item \textbf{Personal-data screen.} Regular-expression patterns reject names, dates of birth, age statements, nationality and marital-status statements, passport numbers, email addresses, and phone numbers.
\item \textbf{Exact duplicates.} The pair of strings $(\texttt{job\_text}, \texttt{pos\_resume\_text})$ must differ from every kept pair.
\item \textbf{Near-duplicates.} With $\mathbf{v}_i$ the TF-IDF vector of the concatenated pair, a candidate is dropped if $\cos(\mathbf{v}_i, \mathbf{v}_j) > 0.95$ for any kept pair $j$.
\end{enumerate}
Every rejection is appended to a log with the failed gate. An occupation left below its quota after filtering is refilled by generating new rows for that occupation with fresh seeds, up to three attempts, so no occupation receives rows generated for another.

\subsubsection{Bulk Control and Corpus Composition}
\label{sec:method-esco-bulk}

Each occupation received a base quota of
\begin{equation}
Q = \left\lfloor \frac{100{,}000}{2{,}922} \right\rfloor = 34
\label{eq:quota}
\end{equation}
pairs. A controller processed 25 occupations per chunk, drew them across the ISCO major groups, and saved its state after each chunk so the run could resume after an interruption. After every occupation reached its quota, a top-up pass added one further pair to selected occupations until the file held exactly 100,000 rows. Table~\ref{tab:syn-comp} gives the composition of the delivered file.

\begin{table}[t]
\centering
\caption{Composition of the 100,000 delivered synthetic pairs.}
\label{tab:syn-comp}
\small
\begin{tabular}{@{}llr@{}}
\toprule
Dimension & Value & Rows \\
\midrule
Collar & white (ISCO 1-4) & 63,666 \\
 & blue (ISCO 5-9) & 36,334 \\
\addlinespace
Seniority & junior & 33,541 \\
 & mid & 33,294 \\
 & senior & 33,165 \\
\addlinespace
\texttt{score} & 1.0 & 47,350 \\
 & 0.6 & 49,932 \\
 & 0.3 & 2,718 \\
\bottomrule
\end{tabular}
\end{table}

The generation also shipped two artifacts the iteration-5 notebook did not use: an occupation-level 80\%/10\%/10\% split of the 2,922 occupations (2,338 train, 292 validation, 292 test, stratified by collar and major group) and a batch sampler that limits a batch of 64 to one row per occupation, so that in-batch MNRL negatives come from distinct occupations. The notebook instead appended all 100,000 rows to the NA training split, as described below.

\subsubsection{Output Columns and Labels}
\label{sec:method-esco-labels}

The delivered file has the four columns of the NA training rows: \texttt{job\_text}, \texttt{pos\_resume\_text}, \texttt{STATUS\_BOOL}, and \texttt{score}. \texttt{STATUS\_BOOL} is 1 for every row; the corpus holds positives only, and in-batch sampling during MNRL training supplies the negatives. \texttt{score} is a match-strength label with three levels, $\texttt{score} \in \{1.0, 0.6, 0.3\}$, where fuller variants with higher skill coverage take the higher values; the delivered counts are 47,350, 49,932, and 2,718 (Table~\ref{tab:syn-comp}). The loss of Section~\ref{sec:method-objective} does not read \texttt{score}.
\subsubsection{Integration into the Training Set}
\label{sec:method-esco-integration}

The iteration-5 training set combines the 100,000 synthetic pairs with the
applicant-tracking training positives that underlie the Source MNRL model
of \citet{semantic2026matching}. Those positives come from the North
American structured corpus (221,086 submission rows, 51,523 jobs), split
by job identifier with NumPy seed 42 into 90\%/5\%/5\%
training/validation/test partitions (46,370 / 2,576 / 2,577 jobs). The
synthetic file is appended to the training partition only; validation and
test stay on the earlier split.
\texttt{STATUS\_BOOL} is renamed to \texttt{selection}. No synthetic pair
is held out of training.

Three operations are then applied. A text filter $\rho$ removes the first
\texttt{Location:} line inside the \texttt{[PROFESSIONAL PROFILE]} section
of every resume and leaves the other sections unchanged; the iteration-3
notebook had no such filter. Rows with $\texttt{selection}=1$ are kept.
Exact duplicates on the $(\texttt{job\_text}, \texttt{pos\_resume\_text})$
pair are dropped. The MNRL training set is
\begin{equation}
\mathcal{D}_{5}
=
\mathrm{dedup}\Big\{
\big(x_{\mathrm{job}},\,\rho(x_{\mathrm{cv}})\big)
\;\big|\;
(x_{\mathrm{job}},x_{\mathrm{cv}},b)\in
\mathcal{D}_{\mathrm{syn}}\cup\mathcal{D}^{\mathrm{train}}_{\mathrm{ATS}},\;
b=1
\Big\},
\label{eq:d5}
\end{equation}
where $\mathcal{D}_{\mathrm{syn}}$ is the set of 100,000 ESCO pairs,
$\mathcal{D}^{\mathrm{train}}_{\mathrm{ATS}}$ is the applicant-tracking
training partition, and $b$ is the \texttt{selection} value.

The model card records $|\mathcal{D}_{5}| = 200{,}099$ training pairs,
which is 89,616 more than the 110,483 pairs of iteration 3. The sum of the
two positive sources is $100{,}000+110{,}483=210{,}483$; the difference of
10,384 is the count removed when Equation~\eqref{eq:d5} keeps
$\texttt{selection}=1$ and drops exact duplicates on
$(\texttt{job\_text},\,\rho(\texttt{pos\_resume\_text}))$ after the
location filter. Local artifacts do not record how many of those 10,384
rows were removed by the selection filter versus by exact deduplication
after $\rho$, so this paper reports only the net reduction.

Validation is the applicant-tracking validation partition only (no
synthetic pairs). The reported run uses a validation set of 20,692 rows.
The model card and trainer evaluation logs record this count; at every
checkpoint,
$\mathrm{eval\_samples\_per\_second}\times\mathrm{eval\_runtime}$
reconciles to 20,692, and \texttt{train\_updated.py} loads every row of
the validation CSV as an evaluation pair without filtering on
\texttt{selection}. In the first 1,000 pairs sampled by the model card, job
texts average 489 tokens and resume texts 928 tokens, and both maxima sit
at the 1,024-token limit. Synthetic and applicant-tracking texts use the
same bracketed section headers, so $\rho$ acts on both in the same way.
Generation reads only the ESCO catalogue and the two prompts. No job
order, candidate record, or Portugal evaluation document entered the
pipeline. The eight location labels are city names (including Lisbon);
they are not Portugal evaluation texts.

\subsection{Domain Fine-Tuning}
\label{sec:method-finetune}

\subsubsection{Backbone and Embedding Construction}
\label{sec:method-backbone}

The ESCO run initializes from \texttt{google/embeddinggemma-300m} \citep{embeddinggemma2025}, not from the Source checkpoint. Its transformer has 24 layers with hidden size 768 and bidirectional attention. The trainer wraps the transformer weights in a three-module Sentence-Transformers stack,
\begin{equation}
f_\theta
=
\mathrm{Normalize}
\circ
\mathrm{MeanPool}
\circ
\mathrm{Transformer}_\theta .
\label{eq:st-stack}
\end{equation}
For a tokenized input with contextual states $\mathbf{h}_1,\ldots,\mathbf{h}_L$ and attention mask $m_\ell\in\{0,1\}$, mean pooling and L2 normalization give
\begin{equation}
\mathbf{z}
=
\frac{1}{\sum_{\ell=1}^{L} m_\ell}\sum_{\ell=1}^{L} m_\ell\,\mathbf{h}_\ell,
\qquad
\mathbf{e}
=
\frac{\mathbf{z}}{\lVert\mathbf{z}\rVert_2}
\in\mathbb{R}^{768}.
\label{eq:mean-pool}
\end{equation}
Cosine similarity between two outputs is then the inner product $s(\mathbf{u},\mathbf{v})=\mathbf{u}^\top\mathbf{v}$.

Two properties of this stack differ from the released model. The released Sentence-Transformers package of EmbeddingGemma has five modules: the transformer, pooling, two dense layers, and normalization; the fine-tuned stack omits the two dense layers. The released package also defines a query prompt (\texttt{task: search result | query: }) and a document prompt (\texttt{title: none | text: }), while the saved configuration of the fine-tuned model sets both prompts to the empty string. Job text and resume text therefore pass through the same function $f_\theta$ in training and at inference. The Source model \texttt{mnrl\_iterate\_3\_} has the same three-module stack and empty prompts.

\subsubsection{Objective}
\label{sec:method-objective}

Given a batch of $N$ positive pairs $\{(a_i,p_i)\}_{i=1}^{N}$ with job embeddings $\mathbf{a}_i=f_\theta(a_i)$ and resume embeddings $\mathbf{p}_i=f_\theta(p_i)$, define the logits
\begin{equation}
S_{ij}
=
\tau\, s(\mathbf{a}_i,\mathbf{p}_j)
=
\tau\,\mathbf{a}_i^\top\mathbf{p}_j .
\label{eq:mnrl-logits}
\end{equation}
MNRL is the mean cross-entropy of identifying the diagonal positive among the $N$ resumes in the batch \citep{henderson2017efficient,oord2018representation}:
\begin{equation}
\mathcal{L}_{\mathrm{MNRL}}
=
-\frac{1}{N}\sum_{i=1}^{N}
\log
\frac{e^{S_{ii}}}{\sum_{j=1}^{N} e^{S_{ij}}}
=
\frac{1}{N}\sum_{i=1}^{N}
\Bigg(
-S_{ii}
+
\log\sum_{j=1}^{N} e^{S_{ij}}
\Bigg).
\label{eq:mnrl}
\end{equation}
With $p_{ij}=e^{S_{ij}}/\sum_{k} e^{S_{ik}}$, the gradient with respect to a logit is
\begin{equation}
\frac{\partial \mathcal{L}_{\mathrm{MNRL}}}{\partial S_{ij}}
=
\frac{1}{N}\big(p_{ij}-\mathbf{1}[i=j]\big),
\label{eq:mnrl-grad}
\end{equation}
so each in-batch negative is pushed away in proportion to its softmax mass. A model that assigns equal similarity to all pairs has loss $\ln N$.

The loss class is \texttt{CachedMultipleNegativesRankingLoss} with cosine similarity, scale $\tau=20$ (temperature $1/\tau=0.05$, the library default), and chunk size $B_{\mathrm{mini}}=64$. The batch sampler is \texttt{NO\_DUPLICATES}, which keeps identical texts out of one batch, so a job that has several positive resumes cannot contribute one of them as a negative for another. No hard negatives are stored; all negatives are in-batch.

Gradient caching \citep{gao2021scaling} computes Equation~\eqref{eq:mnrl} in two passes, shown in Algorithm~\ref{alg:cached-mnrl}. The first pass embeds the batch in chunks of $B_{\mathrm{mini}}$ texts without a computation graph and stores $\partial\mathcal{L}/\partial\mathbf{e}$ for every embedding. The second pass re-embeds each chunk with a graph and backpropagates the stored gradients. The resulting parameter gradient equals that of a single full-batch pass, and peak activation memory is set by $B_{\mathrm{mini}}$, independent of $N$.

\begin{algorithm}[t]
\caption{Cached MNRL fine-tuning as run for \texttt{mnrl\_iterate5\_esco}}
\label{alg:cached-mnrl}
\begin{algorithmic}[1]
\Require Encoder $f_{\theta_0}$; pair set $\mathcal{D}_{5}$; batch size $N$; chunk size $B_{\mathrm{mini}}$; accumulation $G$
\Require Scale $\tau$; peak learning rate $\eta$; epochs $E$
\State $\theta = \theta_0$; \quad $\mathbf{g} = \mathbf{0}$; \quad $u = 0$
\For{$e = 1$ to $E$}
  \For{each batch $\mathcal{B}=\{(a_i,p_i)\}_{i=1}^{N}$ drawn by the \texttt{NO\_DUPLICATES} sampler}
    \State Split $\{a_i\}$ and $\{p_i\}$ into chunks of at most $B_{\mathrm{mini}}$ texts
    \State \textbf{Pass 1 (no graph):} $\mathbf{a}_i = f_\theta(a_i)$ and $\mathbf{p}_i = f_\theta(p_i)$ for all $i$
    \State $S_{ij} = \tau\,\mathbf{a}_i^\top\mathbf{p}_j$; \quad $\mathcal{L} = -\frac{1}{N}\sum_{i}\log\big(e^{S_{ii}}/\sum_{j}e^{S_{ij}}\big)$
    \State Store $\mathbf{c}^{a}_i = \partial\mathcal{L}/\partial\mathbf{a}_i$ and $\mathbf{c}^{p}_i = \partial\mathcal{L}/\partial\mathbf{p}_i$
    \State \textbf{Pass 2 (with graph):} per chunk, recompute embeddings and backpropagate $\sum_i \langle\mathbf{c}_i, f_\theta(\cdot)\rangle$
    \State $\mathbf{g} = \mathbf{g} + \nabla_\theta\mathcal{L}/G$; \quad $u = u+1$
    \If{$u \bmod G = 0$}
      \State Clip $\lVert\mathbf{g}\rVert_2$ to $1.0$; apply one AdamW step at rate $\eta_t$; $\mathbf{g}=\mathbf{0}$
    \EndIf
  \EndFor
\EndFor
\State \Return $f_\theta$
\end{algorithmic}
\end{algorithm}

\subsubsection{Training Run and Hyperparameters}
\label{sec:method-hparams}

Training ran as Azure ML job \texttt{mnrl-phase-stable\_5\_esco\_100k} with \texttt{SentenceTransformerTrainer} from Sentence-Transformers 5.2.0 (Transformers 4.55.0, PyTorch 2.7.1 with CUDA 12.6, Accelerate 1.7.0, Datasets 4.0.0, Python 3.10.18). Table~\ref{tab:hparams} lists the settings stored in the model card and in \texttt{trainer\_state.json} of the final checkpoint. The optimizer is AdamW \citep{loshchilov2019decoupled} with a linear warmup over the first 10\% of steps followed by cosine decay to zero.

\begin{table}[t]
\centering
\caption{Hyperparameters of the deployed iteration-5 run, as recorded in the model card and \texttt{trainer\_state.json} of \texttt{checkpoint-37518}.}
\label{tab:hparams}
\small
\begin{tabular}{@{}lll@{}}
\toprule
Hyperparameter & Value & Note \\
\midrule
Base model & \texttt{google/embeddinggemma-300m} & Transformer weights only \\
Loss & Cached MNRL & \texttt{similarity\_fct = cos\_sim} \\
Scale $\tau$ & $20.0$ & Library default \\
Chunk size $B_{\mathrm{mini}}$ & $64$ & Larger than $N$; see text \\
Training pairs & $200{,}099$ & $|\mathcal{D}_{5}|$, Equation~\eqref{eq:d5} \\
Epochs $E$ & $3$ & \\
Per-device train batch size $N$ & $8$ & $7$ in-batch negatives per anchor \\
Gradient accumulation $G$ & $2$ & $16$ pairs per optimizer step \\
Optimizer steps & $37{,}518$ & $12{,}506$ per epoch \\
Peak learning rate $\eta$ & $2\times10^{-5}$ & Reached near step $3{,}752$ \\
LR schedule & Cosine & Warmup ratio $0.1$ \\
Weight decay & $0.01$ & \\
Optimizer & \texttt{adamw\_torch\_fused} & $\beta_1=0.9$, $\beta_2=0.999$, $\epsilon=10^{-8}$ \\
Gradient clipping & $1.0$ & Max norm \\
Max sequence length & $1024$ tokens & \\
Precision & \texttt{bf16} & \\
Attention backend & SDPA & Trainer argument \\
Batch sampler & \texttt{NO\_DUPLICATES} & \\
Dataloader & 4 workers, drop last & \\
Seed & $42$ & \\
Evaluation batch size & $128$ & \\
Evaluation and save interval & $2000$ steps & Last two checkpoints kept \\
Logging interval & $50$ steps & \\
Saved checkpoints & $36{,}000$ and $37{,}518$ & \texttt{global\_step = 37518} \\
\bottomrule
\end{tabular}
\end{table}

The step count follows from the data size. With $N=8$ and incomplete batches dropped, one epoch has $\lfloor 200{,}099/8\rfloor = 25{,}012$ batches, which is $12{,}506$ optimizer steps at $G=2$ and $37{,}518$ steps over three epochs. Because $B_{\mathrm{mini}}=64$ exceeds $N=8$, each batch is embedded in a single chunk, so the two-pass procedure of Algorithm~\ref{alg:cached-mnrl} produced the same gradients as plain MNRL and saved no memory in this run. Gradient accumulation averages two batches per optimizer step and leaves the softmax denominator of Equation~\eqref{eq:mnrl} at eight resumes.

The training notebook contains a job definition with \texttt{epochs=1}, \texttt{batch\_size=128}, and \texttt{grad\_accum=2}. The saved state of the reported run records three epochs and a per-device batch size of 8, and this paper uses those reported values throughout. The model card of the Source model \texttt{mnrl\_iterate\_3\_} (the Cached-MNRL checkpoint retained in \citet{semantic2026matching}) records the same settings (batch size 8, accumulation 2, three epochs, learning rate $2\times10^{-5}$, warmup ratio 0.1, 20,715 steps on 110,483 pairs). The batch size of 128 and single epoch listed for that model in \citet{semantic2026matching} describe the notebook configuration and differ from its model card. The exported ESCO model is the final-step state, since \texttt{load\_best\_model\_at\_end} is off and no best checkpoint is recorded.

\subsection{Offline Training Diagnostics}
\label{sec:method-diagnostics}

\subsubsection{Post-Hoc Suite as Configured}
\label{sec:method-posthoc}

The trainer script \texttt{train\_updated.py} runs with \texttt{evaluator=None}. During training it logs the training loss, learning rate, and gradient norm every 50 optimizer steps and the MNRL loss on the validation file every 2,000 steps, all to MLflow. After the last step it runs a post-hoc suite on the validation and test files and logs the results under \texttt{posthoc/val} and \texttt{posthoc/test}.

The suite encodes each unique job with \texttt{encode\_query} and each unique resume with \texttt{encode\_document}, both with normalized \texttt{float32} output, and computes one similarity per row,
\begin{equation}
s_i
=
\big(\mathbf{e}^{\mathrm{job}}_i\big)^\top
\big(\mathbf{e}^{\mathrm{cv}}_i\big).
\label{eq:pair-sim}
\end{equation}
When a \texttt{score} column $y_i$ is present, it reports regression diagnostics:
\begin{align}
&\mathrm{Pearson}(s,y),\qquad \mathrm{Spearman}(s,y),
\label{eq:corr}\\
&\mathrm{MAE}=\tfrac{1}{n}\sum_i |s_i-y_i|,\qquad
\mathrm{MSE}=\tfrac{1}{n}\sum_i (s_i-y_i)^2 .
\label{eq:mae-mse}
\end{align}
When a \texttt{selection} column is present, it is mapped to binary labels $b_i$ (listed strings such as \texttt{hired} or \texttt{rejected}, or a numeric value thresholded at 0.5). The suite then reports ROC-AUC, PR-AUC, and accuracy, precision, recall, and F1 at the threshold
\begin{equation}
t^\star
=
\arg\max_{t\in\mathcal{T}}
\mathrm{F1}\big(b,\;\mathbf{1}[s\ge t]\big),
\label{eq:f1-thr}
\end{equation}
where $\mathcal{T}$ is the set of unique similarities, or a 2,000-point quantile grid when there are more.

Per-job ranking is computed for jobs that have at least two rows and both label values. Rows are sorted by $s$ within the job, and
\begin{equation}
\mathrm{Recall@}K
=
\frac{1}{|\mathcal{Q}|}
\sum_{q\in\mathcal{Q}}
\mathbf{1}\big[\exists\, d\in \mathrm{Top}K(q):\; b_d=1\big],
\qquad K\in\{1,3,5,10\}.
\label{eq:recallk}
\end{equation}
The post-hoc values of the iteration-5 run were written to MLflow inside the Azure ML job and are absent from the local checkpoint directory. This paper therefore reports no Pearson, Spearman, MAE, MSE, AUC, F1, or Recall@$K$ numbers for the run.

\subsubsection{Logged Loss Values}
\label{sec:method-losses}

The quantities available locally are the 750 training-loss records and 18 validation-loss records in \texttt{trainer\_state.json}. Each training-loss record is the mean over the preceding 50 optimizer steps at batch size 8. The first record (step 50) is 1.9041, close to the uniform-similarity value $\ln 8 = 2.079$. The loss is 0.9652 at step 200, 0.4537 at step 1,000, and 0.3873 at step 2,000. The last record (step 37,500) is 0.1551, and the lowest single record is 0.0814 at step 29,100. Averaged over the 250 records of each epoch, the training loss is about 0.344, 0.180, and 0.132 for epochs 1, 2, and 3.

Table~\ref{tab:loss-log} gives the validation loss at every evaluation step with the training-loss record logged at the same step. Validation loss falls from 3.5166 at step 2,000 to 2.9739 at step 12,000, reaches its minimum of 2.9658 at step 24,000 near the end of epoch 2, and rises to 2.9921 at step 36,000. The two losses are on different scales. Validation uses batches of 128, for which the uniform-similarity value is $\ln 128 = 4.852$, and the local trainer code passes every row of the validation file to the loss as a positive pair without filtering on \texttt{selection}.

\begin{table}[t]
\centering
\caption{Training loss (50-step mean, batch size 8) and validation loss (batch size 128) at each evaluation step, from \texttt{trainer\_state.json} and the model card.}
\label{tab:loss-log}
\small
\begin{tabular}{@{}rrrr@{\hspace{2.2em}}rrrr@{}}
\toprule
Step & Epoch & Train & Val & Step & Epoch & Train & Val \\
\midrule
2,000  & 0.16 & 0.3873 & 3.5166 & 20,000 & 1.60 & 0.1668 & 2.9933 \\
4,000  & 0.32 & 0.3745 & 3.3342 & 22,000 & 1.76 & 0.1682 & 2.9774 \\
6,000  & 0.48 & 0.3229 & 3.1969 & 24,000 & 1.92 & 0.1667 & 2.9658 \\
8,000  & 0.64 & 0.2489 & 3.1443 & 26,000 & 2.08 & 0.0968 & 2.9765 \\
10,000 & 0.80 & 0.2347 & 3.0858 & 28,000 & 2.24 & 0.1091 & 2.9835 \\
12,000 & 0.96 & 0.2825 & 2.9739 & 30,000 & 2.40 & 0.1549 & 2.9863 \\
14,000 & 1.12 & 0.2264 & 3.0525 & 32,000 & 2.56 & 0.1123 & 2.9911 \\
16,000 & 1.28 & 0.2080 & 2.9715 & 34,000 & 2.72 & 0.1706 & 2.9913 \\
18,000 & 1.44 & 0.1364 & 3.0141 & 36,000 & 2.88 & 0.1716 & 2.9921 \\
\bottomrule
\end{tabular}
\end{table}

\subsection{Portugal Retrieval Evaluation Setup}
\label{sec:method-portugal}

\subsubsection{Jobs, Candidates, and Arms}
\label{sec:method-arms}

The query set is 2,315 structured job descriptions for Portugal, each with a job-order identifier, a title, a city, and a structured text field. The judge script reads the sections \texttt{JOB\_SUMMARY}, \texttt{REQUIRED\_SKILLS}, \texttt{PREFERRED\_SKILLS}, and \texttt{WORK\_EXPERIENCE} from that field. Candidates are the documents of the Portugal partition of a production candidate container in Azure Cosmos DB; a count taken on 31 October 2026 returned 37,923 documents in that partition. Each document carries a \texttt{structured\_resume} field with the sections \texttt{CANDIDATE\_SUMMARY}, \texttt{WORK\_EXPERIENCE}, \texttt{SKILLS}, \texttt{LOCATIONS}, and \texttt{EDUCATION}. These section names differ from the NA headers of Section~\ref{sec:method-esco}.

Table~\ref{tab:arms} defines the three arms. The Source arm is the Cached-MNRL EmbeddingGemma checkpoint from \citet{semantic2026matching}: it queries the production container and uses the vectors already stored there by \texttt{mnrl\_iterate\_3\_}. For the Base and ESCO arms, the Portugal documents were copied into two experiment containers and re-embedded on GPU from the \texttt{structured\_resume} field with \texttt{encode\_document} (normalized output, batch size 256, maximum sequence length 1,024). Every re-embedded document is stamped with an \texttt{embedding\_model\_version} tag. All vectors have 768 dimensions and are compared by cosine distance.

\begin{table}[t]
\centering
\caption{Embedding arms of the Portugal evaluation. Source is the MNRL baseline of \citet{semantic2026matching}. T = transformer, P = mean pooling, D = dense layer, N = L2 normalization. Candidate vectors are read from the production container as stored (Source) or re-embedded into an experiment container (Base, ESCO).}
\label{tab:arms}
\small
\begin{tabular}{@{}llrlll@{}}
\toprule
Arm & Encoder & Train pairs & Stack & Prompts & Candidate vectors \\
\midrule
Source & \texttt{mnrl\_iterate\_3\_} & $110{,}483$ & T-P-N & Empty & As stored \\
Base & \texttt{embeddinggemma-300m} & $0$ & T-P-D-D-N & Released & Re-embedded \\
ESCO & \texttt{mnrl\_iterate5\_esco} & $200{,}099$ & T-P-N & Empty & Re-embedded \\
\bottomrule
\end{tabular}
\end{table}

\subsubsection{Retrieval}
\label{sec:method-retrieval}

For each job and arm, the structured job text is encoded with the arm's model through \texttt{encode\_query} with normalized output and a maximum sequence length of 1,024. The query vector is sent to that arm's container with the following query (projection abridged):
\begin{verbatim}
SELECT TOP 20 c.id, c.structured_resume,
       VectorDistance(c.embedding, @embedding) AS retrieval_score
FROM c
WHERE c.partition_country = @country
  AND IS_DEFINED(c.embedding)
  AND IS_DEFINED(c.structured_resume)
ORDER BY VectorDistance(c.embedding, @embedding)
\end{verbatim}
with \texttt{@country = "Portugal"}. The Base and ESCO arms add an equality filter on \texttt{embedding\_model\_version}. The client stops reading after 20 rows and removes duplicate identifiers. Under the container cosine policy, Azure Cosmos DB treats \texttt{ORDER BY VectorDistance(...)} as a nearest-neighbour ordering (most similar first) without an explicit \texttt{ASC}/\texttt{DESC} clause. An early client path then re-sorted the projected score ascending and labelled that order as rank 1 to 20, which inverted the Top-20 ranking relative to similarity. All $\mathrm{mean@}k$, nDCG, and cascade results in this paper use the corrected nearest-first order (the stored list reversed). The LLM judges still saw the pre-correction \texttt{RETRIEVAL\_RANK} field in the prompt; candidate relevance scores themselves were not re-queried.

The search uses vector similarity alone. The full-text score, Reciprocal Rank Fusion, geographic radius filter, business-rule filters, and score adjustments of the production pipeline in \citet{semantic2026matching} are all switched off. All $2{,}315\times3$ result files exist, and every one holds exactly 20 candidates. Across jobs, the Source and ESCO lists share 5.69 of 20 candidates on average, Source and Base share 2.90, and Base and ESCO share 3.17. The union of the three lists has 50.0 unique candidates per job on average (minimum 24, maximum 60).

\subsection{LLM-as-Judge Protocol (v2)}
\label{sec:method-judge}

\subsubsection{Inputs}
\label{sec:method-judge-inputs}

For each job, the script collects the three Top-20 lists in the order Source, Base, ESCO and removes repeated candidate identifiers, keeping the first occurrence. The unique candidates are cut into consecutive batches of five, and each batch is sent to the judge in one chat request together with a compact job block. A candidate retrieved by more than one arm is scored once per judge and job, and the score is cached by candidate identifier and reused for every arm that retrieved the candidate.

Table~\ref{tab:judge-fields} lists the fields of the two blocks. Section text is taken from the bracketed header up to the next header and truncated to a character limit; when a header is absent, the start of the full text is used under the same limit. Candidates within a batch are separated by a line of five hyphens. The prompt does not name the arm. It does include the retrieval rank of the candidate in the first arm, in the order above, that retrieved it.

\begin{table}[t]
\centering
\caption{Fields shown to the judge and their character limits.}
\label{tab:judge-fields}
\small
\begin{tabular}{@{}llr@{}}
\toprule
Block & Field (source section) & Limit \\
\midrule
Job & \texttt{TITLE}, \texttt{CITY} & none \\
Job & \texttt{JOB\_SUMMARY} & 1000 \\
Job & \texttt{REQUIRED\_SKILLS} & 600 \\
Job & \texttt{PREFERRED\_SKILLS} & 350 \\
Job & \texttt{WORK\_EXPERIENCE\_EXPECTATIONS} (\texttt{WORK\_EXPERIENCE}) & 500 \\
\addlinespace
Candidate & \texttt{CANDIDATE\_LOCAL\_ID} (C1 to C5), \texttt{CANDIDATE\_ID}, \texttt{RETRIEVAL\_RANK} & none \\
Candidate & \texttt{SUMMARY} (\texttt{CANDIDATE\_SUMMARY}) & 500 \\
Candidate & \texttt{EXPERIENCE} (\texttt{WORK\_EXPERIENCE}) & 450 \\
Candidate & \texttt{SKILLS} & 320 \\
Candidate & \texttt{LOCATION} (\texttt{LOCATIONS}) & 100 \\
Candidate & \texttt{EDUCATION} & 120 \\
\bottomrule
\end{tabular}
\end{table}

\subsubsection{Prompts and Rubric}
\label{sec:method-judge-prompts}

All five judges receive the same system prompt and the same user prompt template. The system prompt is reproduced below; its third sentence is one line in the script and is wrapped here for typesetting.
{\footnotesize
\begin{verbatim}
You are a strict technical recruiter scoring candidate-job fit.
Score EACH candidate independently against the job (absolute scale).
Do not rank relative to other candidates in the batch except as needed for
consistency with the rubric.
Return JSON only.
\end{verbatim}
}
The user prompt template follows, with \texttt{\{job\_block\}} and \texttt{\{batch\_text\}} replaced by the blocks of Table~\ref{tab:judge-fields}.
{\footnotesize
\begin{verbatim}
JOB
===
{job_block}

CANDIDATES TO SCORE (batch)
===========================
{batch_text}


Relevance scale (integer 1-5):
  5 = Strong match: core role/experience + most required skills clearly present
  4 = Good match: right role family; most key requirements covered with minor gaps
  3 = Partial match: related experience/skills but notable gaps or seniority mismatch
  2 = Weak match: only tangential overlap
  1 = Poor / clear mismatch

Also score (integers 1-5):
  role_match, skills_match, seniority_match
location_ok: true/false/unknown (based on provided LOCATION vs job CITY if possible)


Return JSON:
{
  "scores": [
    {
      "candidate_local_id": "C1",
      "candidate_id": "<id>",
      "relevance": <1-5>,
      "role_match": <1-5>,
      "skills_match": <1-5>,
      "seniority_match": <1-5>,
      "location_ok": "true"|"false"|"unknown",
      "rationale": "<1-2 sentences>"
    }
  ]
}

Rules:
- Include exactly one object per candidate in the batch.
- candidate_local_id must match C1..Cn from the input.
- relevance is the primary overall fit score.
\end{verbatim}
}

The \texttt{relevance} field is the only score used in the analysis. The three sub-scores, \texttt{location\_ok}, and the rationale are stored with each record. Responses are requested in JSON mode. A response is accepted when it holds one object per candidate, matched by identifier or by local identifier, and an integer relevance from 1 to 5; a missing or non-numeric sub-score is replaced by the relevance value.

\subsubsection{Judges and Execution}
\label{sec:method-judges}

Table~\ref{tab:judges} lists the five judges. GPT-4.1-mini and GPT-5-mini are called through Azure OpenAI, and the other three through OpenAI-compatible endpoints. Temperature is 0 for four judges. GPT-5-mini is called without a temperature argument and with a completion limit of 4,096 tokens, and Kimi-K2.6 is called with \texttt{reasoning\_effort=none}. Judges do not see each other's scores.

A failed request is retried up to six times with exponential back-off. A job whose scoring still fails is restarted from an empty cache up to two more times. Jobs and batches are scored in parallel under a cap on open requests (16 for Llama-3.3-70B, GPT-5-mini, and Mistral-Large-3; 4 in the final Kimi-K2.6 run). All five judges completed all 2,315 jobs with no job left in an error state; the last column of Table~\ref{tab:judges} counts the jobs that completed on the first attempt.

\begin{table}[t]
\centering
\caption{Judge models and run status. Top-$N$ is 20 and batch size is 5 for every judge. Kimi-K2.6 runs with \texttt{reasoning\_effort=none}.}
\label{tab:judges}
\small
\begin{tabular}{@{}lllrr@{}}
\toprule
Judge & Model & Sampling & Jobs / errors & First attempt \\
\midrule
GPT-4.1-mini & GPT-4.1-mini & temperature 0 & 2315 / 0 & 2314 \\
Kimi-K2.6 & Kimi-K2.6 & temperature 0 & 2315 / 0 & 2309 \\
Llama-3.3-70B & Llama-3.3-70B-Instruct & temperature 0 & 2315 / 0 & 2315 \\
GPT-5-mini & GPT-5-mini & service default & 2315 / 0 & 1652 \\
Mistral-Large-3 & Mistral-Large-3 & temperature 0 & 2315 / 0 & 1638 \\
\bottomrule
\end{tabular}
\end{table}

\subsubsection{Metrics}
\label{sec:method-metrics}

Let $r^{(j)}_{q,a,i}\in\{1,\ldots,5\}$ be the relevance that judge $j$ assigns to the candidate at retrieval rank $i$ of arm $a$ for job $q$. Mean relevance at cut-off $k$ is
\begin{equation}
\mathrm{mean@}k\,(q,a,j)
=
\frac{1}{k}\sum_{i=1}^{k} r^{(j)}_{q,a,i},
\qquad k\in\{5,10,20\}.
\label{eq:meank}
\end{equation}
Graded ranking quality is measured with nDCG \citep{jarvelin2002ndcg}:
\begin{equation}
\mathrm{DCG@}k
=
\sum_{i=1}^{k}\frac{2^{r_i}-1}{\log_2(i+1)},
\qquad
\mathrm{nDCG@}k
=
\frac{\mathrm{DCG@}k}{\mathrm{IDCG@}k},
\label{eq:ndcg}
\end{equation}
where $\mathrm{IDCG@}k$ is the DCG of the same arm's 20 scores sorted in descending order. Candidates retrieved only by the other two arms do not enter the ideal ranking. nDCG therefore measures how well an arm orders the 20 candidates it retrieved and is insensitive to the overall relevance level of that set, which $\mathrm{mean@}k$ captures.

\subsubsection{Win Rule and Consensus}
\label{sec:method-winrule}

Each judge names one winning arm per job by a cascade. The arm with the highest $\mathrm{mean@}20$ wins. If two or three arms tie on $\mathrm{mean@}20$ (tolerance $10^{-9}$), the tied arm with the highest $\mathrm{mean@}10$ wins, and a remaining tie is decided by $\mathrm{mean@}5$. Jobs still tied after $\mathrm{mean@}5$ are assigned by alphabetical order of the arm identifiers (\texttt{base}, \texttt{esco}, \texttt{source\_mnrl}), so the rule yields exactly one winner $w_j(q)$ for every job. Section~\ref{sec:results-wins} reports how many jobs reach each stage.

Consensus across the five judges is defined on the winners. Arm $a$ is the majority winner of job $q$ when at least three judges name it,
\begin{equation}
\sum_{j=1}^{5}\mathbf{1}\big[w_j(q)=a\big]\;\ge\;3,
\label{eq:majority}
\end{equation}
and the unanimous winner when all five do. The agreement rate of two judges $j$ and $j'$ is the share of jobs with $w_j(q)=w_{j'}(q)$. We also report Cohen's $\kappa$ \citep{cohen1960coefficient} for each pair and Fleiss' $\kappa$ \citep{fleiss1971measuring} for the five judges together.

For two arms $a$ and $b$ and judge $j$, the paired difference is
\begin{equation}
\Delta_{a,b}(j)
=
\frac{1}{|\mathcal{Q}|}\sum_{q\in\mathcal{Q}}
\Big(\mathrm{mean@}20\,(q,a,j)-\mathrm{mean@}20\,(q,b,j)\Big),
\label{eq:delta}
\end{equation}
reported with the share of jobs whose difference is positive. Confidence intervals are 95\% percentile intervals from a paired bootstrap over jobs with 10,000 resamples and seed 42 \citep{efron1993introduction}. Raw scores are compared within a judge only, because the judges use the 1-5 scale at different levels.

\subsubsection{Why Candidate-Level Scoring Replaced the Holistic v1 Judge}
\label{sec:method-v1}

The first version of the judge (v1) sent one request per job. The prompt held the job and three blinded shortlists labelled A, B, and C with ten candidates each, and asked for an overall fit score from 1 to 10, a top-of-list quality score from 1 to 10, a mismatch penalty from 0 to 5, and the best shortlist. On a pilot of 237 Portugal jobs with GPT-4.1-mini, v1 named Base in 84 jobs (35.4\%), Source in 81 (34.2\%), and ESCO in 72 (30.4\%). These shares are close to one third each, and v1 produced no per-candidate scores from which to tell whether the lists were of equal quality or the comparison was insensitive.

The v2 protocol changes four things. Each request holds five candidates, where a v1 request held thirty. Scores are absolute and attach to candidates, so $\mathrm{mean@}k$ and nDCG can be computed at any cut-off and the win rule can be changed without new requests. A candidate retrieved by two arms carries one score into both lists. No request asks the model to choose between lists, which removes the dependence on list order reported by \citet{wang2023notfair}. With GPT-4.1-mini on the same 237-job pilot, v2 named ESCO in 124 jobs, Source in 68, and Base in 44, with one job left unresolved.

\section{Results and Analysis}
\label{sec:results}

\subsection{Wins per Judge}
\label{sec:results-wins}

Table~\ref{tab:wins} gives the number of jobs won by each arm. ESCO has the most wins under every judge, between 1,051 (45.4\%, GPT-5-mini) and 1,200 (51.8\%, Kimi-K2.6). Source is second under every judge with 565 to 768 wins, and Base is third with 496 to 610. The gap between Source and Base is 3 to 37 jobs for Llama-3.3-70B, GPT-4.1-mini, and Mistral-Large-3, 59 jobs for Kimi-K2.6, and 272 jobs for GPT-5-mini. GPT-5-mini is also the synthetic-pair generator; Section~\ref{sec:results-generator-judge} compares its ESCO lead with that of the other four judges.

\begin{table}[t]
\centering
\caption{Jobs won by each arm under the cascade rule ($n=2{,}315$ jobs per judge; share of jobs in parentheses).}
\label{tab:wins}
\small
\begin{tabular}{@{}lrrr@{}}
\toprule
Judge & Source & Base & ESCO \\
\midrule
GPT-4.1-mini & 607 (26.2\%) & 582 (25.1\%) & 1126 (48.6\%) \\
Kimi-K2.6 & 587 (25.4\%) & 528 (22.8\%) & 1200 (51.8\%) \\
Llama-3.3-70B & 647 (27.9\%) & 610 (26.3\%) & 1058 (45.7\%) \\
GPT-5-mini & 768 (33.2\%) & 496 (21.4\%) & 1051 (45.4\%) \\
Mistral-Large-3 & 565 (24.4\%) & 562 (24.3\%) & 1188 (51.3\%) \\
\addlinespace
Majority ($\ge 3$ of 5) & 579 (25.0\%) & 518 (22.4\%) & 1121 (48.4\%) \\
Unanimous (5 of 5) & 175 (7.6\%) & 231 (10.0\%) & 505 (21.8\%) \\
\bottomrule
\end{tabular}
\end{table}
\begin{flushleft}\footnotesize
Note: the majority row covers $2{,}218$ jobs ($95.8\%$); the remaining $97$ jobs ($4.2\%$) have no majority (vote pattern $2$-$2$-$1$; see Table~\ref{tab:consensus}).
\end{flushleft}

Table~\ref{tab:decided} shows where the cascade stopped. Between 87.9\% and 90.0\% of jobs are decided by $\mathrm{mean@}20$, and 231 to 281 jobs per judge tie at that cut-off. After $\mathrm{mean@}5$, 5 to 43 jobs per judge remain tied and are assigned by arm identifier. That fallback gives Base 34, 25, 30, 15, and 2 wins and ESCO 9, 9, 3, 13, and 3 wins for the five judges in table order, and gives Source none. Removing these jobs leaves the order of the arms unchanged for every judge.

\begin{table}[t]
\centering
\caption{Stage at which the cascade named a winner (jobs per judge).}
\label{tab:decided}
\small
\begin{tabular}{@{}lrrrr@{}}
\toprule
Judge & $\mathrm{mean@}20$ & $\mathrm{mean@}10$ & $\mathrm{mean@}5$ & Identifier fallback \\
\midrule
GPT-4.1-mini & 2034 & 205 & 33 & 43 \\
Kimi-K2.6 & 2075 & 174 & 32 & 34 \\
Llama-3.3-70B & 2084 & 169 & 29 & 33 \\
GPT-5-mini & 2042 & 207 & 38 & 28 \\
Mistral-Large-3 & 2075 & 208 & 27 & 5 \\
\bottomrule
\end{tabular}
\end{table}

\subsection{Mean Relevance and nDCG}
\label{sec:results-means}

Table~\ref{tab:means} reports the metrics averaged over the 2,315 jobs under the corrected nearest-first rank order. ESCO has the highest value in every column for every judge. On $\mathrm{mean@}20$ the order is ESCO, Source, Base for all five judges, with ESCO between 3.5125 (Kimi-K2.6) and 3.8224 (Mistral-Large-3). The judges differ in level: for the same ESCO lists, Mistral-Large-3 and GPT-5-mini score about 0.25 to 0.31 points higher than GPT-4.1-mini and Kimi-K2.6.

\begin{table}[t]
\centering
\caption{Mean relevance and nDCG by judge and arm, averaged over 2,315 jobs (nearest-first rank order).}
\label{tab:means}
\small
\begin{tabular}{@{}llrrrrr@{}}
\toprule
Judge & Arm & $\mathrm{mean@}5$ & $\mathrm{mean@}10$ & $\mathrm{mean@}20$ & nDCG@10 & nDCG@20 \\
\midrule
GPT-4.1-mini & Source & 3.5819 & 3.5185 & 3.4491 & 0.6618 & 0.8203 \\
 & Base & 3.5407 & 3.4737 & 3.4059 & 0.6486 & 0.8126 \\
 & ESCO & 3.7092 & 3.6325 & 3.5494 & 0.6929 & 0.8424 \\
\addlinespace
Kimi-K2.6 & Source & 3.5388 & 3.4657 & 3.4000 & 0.6464 & 0.8131 \\
 & Base & 3.4659 & 3.3943 & 3.3316 & 0.6320 & 0.8025 \\
 & ESCO & 3.7024 & 3.6073 & 3.5125 & 0.6882 & 0.8410 \\
\addlinespace
Llama-3.3-70B & Source & 3.6930 & 3.6304 & 3.5611 & 0.6724 & 0.8307 \\
 & Base & 3.6561 & 3.5917 & 3.5313 & 0.6555 & 0.8215 \\
 & ESCO & 3.8418 & 3.7580 & 3.6669 & 0.7120 & 0.8566 \\
\addlinespace
GPT-5-mini & Source & 3.8611 & 3.8031 & 3.7375 & 0.6996 & 0.8528 \\
 & Base & 3.7692 & 3.7096 & 3.6448 & 0.6720 & 0.8338 \\
 & ESCO & 3.9406 & 3.8677 & 3.7980 & 0.7164 & 0.8650 \\
\addlinespace
Mistral-Large-3 & Source & 3.8240 & 3.7642 & 3.7035 & 0.6753 & 0.8404 \\
 & Base & 3.7958 & 3.7323 & 3.6701 & 0.6564 & 0.8284 \\
 & ESCO & 3.9893 & 3.9096 & 3.8224 & 0.7149 & 0.8659 \\
\bottomrule
\end{tabular}
\end{table}

In all fifteen rows of Table~\ref{tab:means}, $\mathrm{mean@}5 \ge \mathrm{mean@}10 \ge \mathrm{mean@}20$. Candidates at ranks 1 to 10 therefore score higher on average than candidates at ranks 11 to 20; for GPT-4.1-mini and ESCO the two halves average 3.6325 and 3.4663. The same monotonic pattern holds for Source and Base.

The nDCG columns also favour ESCO. It exceeds Source by 0.017 to 0.042 on nDCG@10 and by 0.012 to 0.028 on nDCG@20, and exceeds Base by 0.044 to 0.059 on nDCG@10. Because the ideal ranking in Equation~\eqref{eq:ndcg} is built from each arm's own list, these gaps mean ESCO both retrieves a stronger Top-20 set and orders that set more consistently with the judge scores than Source or Base.

Table~\ref{tab:shares} restates the result as shares of rubric levels. Under the five judges, 52.81\% to 66.87\% of ESCO's Top-20 candidates are rated 4 or 5, against 47.95\% to 63.78\% for Source and 46.04\% to 59.71\% for Base. The share rated 1 or 2 is 9.36\% to 17.20\% for ESCO, 11.10\% to 20.74\% for Source, and 13.55\% to 24.42\% for Base.

\begin{table}[t]
\centering
\caption{Share of all Top-20 candidates (20 per job, 2,315 jobs) rated 4 or 5 and rated 1 or 2, in percent.}
\label{tab:shares}
\small
\begin{tabular}{@{}lrrrrrr@{}}
\toprule
 & \multicolumn{3}{c}{Rated $\ge 4$} & \multicolumn{3}{c}{Rated $\le 2$} \\
\cmidrule(lr){2-4}\cmidrule(l){5-7}
Judge & Source & Base & ESCO & Source & Base & ESCO \\
\midrule
GPT-4.1-mini & 50.78 & 48.54 & 54.89 & 17.03 & 19.06 & 13.64 \\
Kimi-K2.6 & 47.95 & 46.04 & 52.81 & 20.74 & 24.42 & 17.20 \\
Llama-3.3-70B & 59.69 & 57.87 & 63.86 & 17.64 & 18.71 & 14.15 \\
GPT-5-mini & 63.78 & 58.90 & 66.13 & 11.10 & 13.55 & 9.36 \\
Mistral-Large-3 & 62.03 & 59.71 & 66.87 & 13.75 & 15.53 & 10.34 \\
\bottomrule
\end{tabular}
\end{table}

\subsection{Pairwise Differences}
\label{sec:results-pairwise}

Table~\ref{tab:pairwise} gives the paired $\mathrm{mean@}20$ differences of Equation~\eqref{eq:delta}. ESCO exceeds Source by 0.0605 to 0.1189 and Base by 0.1356 to 0.1809, and all ten intervals exclude zero. A difference of 0.10 in $\mathrm{mean@}20$ equals two rubric points spread over twenty candidates, for example two candidates per job moving from a rating of 3 to a rating of 4. ESCO has the higher $\mathrm{mean@}20$ in 51.4\% to 61.0\% of jobs against Source and in 64.2\% to 68.9\% against Base. Source has the higher value than ESCO in 28.1\% to 37.1\% of jobs, and the remaining 9.8\% to 11.7\% are equal.

\begin{table}[t]
\centering
\caption{Paired differences in $\mathrm{mean@}20$ over 2,315 jobs, with 95\% paired bootstrap intervals and the share of jobs with a positive difference.}
\label{tab:pairwise}
\small
\begin{tabular}{@{}llrcr@{}}
\toprule
Comparison & Judge & $\Delta$ & 95\% interval & Jobs with $\Delta>0$ \\
\midrule
ESCO $-$ Source & GPT-4.1-mini & 0.1004 & [0.0875, 0.1131] & 58.1\% \\
 & Kimi-K2.6 & 0.1125 & [0.1004, 0.1251] & 60.3\% \\
 & Llama-3.3-70B & 0.1058 & [0.0919, 0.1200] & 56.9\% \\
 & GPT-5-mini & 0.0605 & [0.0480, 0.0734] & 51.4\% \\
 & Mistral-Large-3 & 0.1189 & [0.1061, 0.1317] & 61.0\% \\
\addlinespace
ESCO $-$ Base & GPT-4.1-mini & 0.1435 & [0.1291, 0.1578] & 64.7\% \\
 & Kimi-K2.6 & 0.1809 & [0.1654, 0.1965] & 68.9\% \\
 & Llama-3.3-70B & 0.1356 & [0.1203, 0.1507] & 64.2\% \\
 & GPT-5-mini & 0.1532 & [0.1378, 0.1682] & 67.3\% \\
 & Mistral-Large-3 & 0.1523 & [0.1360, 0.1684] & 67.1\% \\
\addlinespace
Source $-$ Base & GPT-4.1-mini & 0.0432 & [0.0256, 0.0608] & 55.9\% \\
 & Kimi-K2.6 & 0.0684 & [0.0520, 0.0852] & 57.4\% \\
 & Llama-3.3-70B & 0.0298 & [0.0113, 0.0478] & 54.9\% \\
 & GPT-5-mini & 0.0927 & [0.0754, 0.1097] & 60.8\% \\
 & Mistral-Large-3 & 0.0334 & [0.0151, 0.0512] & 56.4\% \\
\bottomrule
\end{tabular}
\end{table}

The ESCO lead over Source is larger at the shorter cut-offs: 0.0795 to 0.1653 at $\mathrm{mean@}5$ and 0.0646 to 0.1454 at $\mathrm{mean@}10$, with all bootstrap intervals above zero. For all five judges the lead is smallest at cut-off 20, where $\mathrm{mean@}20$ is invariant to the within-list rank correction. Source exceeds Base by 0.0298 to 0.0927 at $\mathrm{mean@}20$. At $\mathrm{mean@}10$ and $\mathrm{mean@}5$ the Source-Base intervals exclude zero for every judge, including Llama-3.3-70B ($[0.0182, 0.0589]$ and $[0.0129, 0.0618]$).

GPT-5-mini gives the smallest ESCO-Source difference (0.0605) and the largest Source-Base difference (0.0927). Under that judge Source wins 768 jobs, 121 to 203 more than under the other four, and ESCO is ahead of Source in 51.4\% of jobs on $\mathrm{mean@}20$. The other four judges place the ESCO-Source $\mathrm{mean@}20$ difference between 0.1004 and 0.1189.

\subsection{Generator--Judge Overlap}
\label{sec:results-generator-judge}

GPT-5-mini both generated the 100,000 synthetic training pairs and served as one of the five judges. That overlap raises a circularity risk: the ESCO model might learn patterns that please the same model family's scoring habits, which would inflate ESCO's lead under GPT-5-mini relative to judges from other providers. Tables~\ref{tab:wins} and~\ref{tab:pairwise} allow a direct check by separating GPT-5-mini from the other four judges.

Under GPT-5-mini, ESCO wins 1,051 jobs (45.4\%), the lowest ESCO win share of any judge; the other four judges give ESCO between 1,058 and 1,200 wins (45.7\% to 51.8\%). The ESCO$-$Source $\mathrm{mean@}20$ gap is 0.0605 under GPT-5-mini versus 0.1004 to 0.1189 under the other four (mean 0.1094). ESCO still leads Source under GPT-5-mini, but the lead is about 0.05 rubric points smaller than the mean of the non-generator judges, and Source's win count is highest under GPT-5-mini (768 jobs). The same pattern holds for the share of jobs with ESCO $\mathrm{mean@}20$ above Source: 51.4\% under GPT-5-mini against 56.9\% to 61.0\% under the other four. Under a generator-favouritism pattern the ESCO advantage would be largest under GPT-5-mini; under that judge it is the smallest. The ESCO$>$Source$>$Base order still holds for GPT-5-mini and for every non-OpenAI judge in the panel, so the main ranking does not depend on the overlapped judge.

\subsection{Agreement Between Judges}
\label{sec:results-agreement}

Table~\ref{tab:agreement} lists agreement on the winning arm for the ten judge pairs. Agreement ranges from 62.7\% (Llama-3.3-70B with GPT-5-mini) to 71.0\% (GPT-4.1-mini with Mistral-Large-3), and Cohen's $\kappa$ from 0.420 to 0.536. Fleiss' $\kappa$ over the five judges is 0.491, with mean pairwise agreement of 0.678. All of these values fall in the 0.41 to 0.60 band that \citet{landis1977measurement} label moderate.

\begin{table}[t]
\centering
\caption{Pairwise agreement on the winning arm ($n=2{,}315$ jobs).}
\label{tab:agreement}
\small
\begin{tabular}{@{}lrrrr@{}}
\toprule
Judge pair & Agree & Disagree & Rate & Cohen's $\kappa$ \\
\midrule
GPT-4.1-mini, Kimi-K2.6 & 1634 & 681 & 70.6\% & 0.529 \\
GPT-4.1-mini, Llama-3.3-70B & 1565 & 750 & 67.6\% & 0.492 \\
GPT-4.1-mini, GPT-5-mini & 1563 & 752 & 67.5\% & 0.491 \\
GPT-4.1-mini, Mistral-Large-3 & 1643 & 672 & 71.0\% & 0.536 \\
Kimi-K2.6, Llama-3.3-70B & 1522 & 793 & 65.7\% & 0.458 \\
Kimi-K2.6, GPT-5-mini & 1555 & 760 & 67.2\% & 0.480 \\
Kimi-K2.6, Mistral-Large-3 & 1634 & 681 & 70.6\% & 0.523 \\
Llama-3.3-70B, GPT-5-mini & 1451 & 864 & 62.7\% & 0.420 \\
Llama-3.3-70B, Mistral-Large-3 & 1601 & 714 & 69.2\% & 0.513 \\
GPT-5-mini, Mistral-Large-3 & 1538 & 777 & 66.4\% & 0.471 \\
\bottomrule
\end{tabular}
\end{table}

Table~\ref{tab:consensus} breaks the 2,315 jobs down by vote pattern and by the number of judges that name ESCO. A majority winner exists for 2,218 jobs: 1,121 for ESCO, 579 for Source, and 518 for Base. The other 97 jobs split 2-2-1. All five judges name the same arm in 911 jobs (39.4\%), of which 505 are ESCO, 231 Base, and 175 Source. At the other end, 573 jobs (24.8\%) have no judge naming ESCO, and 897 jobs (38.7\%) have at most one.

\begin{table}[t]
\centering
\caption{Vote patterns across the five judges and number of judges naming ESCO ($n=2{,}315$ jobs).}
\label{tab:consensus}
\small
\begin{tabular}{@{}lrr@{\hspace{3em}}lrr@{}}
\toprule
Vote pattern & Jobs & Share & Judges naming ESCO & Jobs & Share \\
\midrule
5-0 (unanimous) & 911 & 39.4\% & 0 & 573 & 24.8\% \\
4-1 & 643 & 27.8\% & 1 & 324 & 14.0\% \\
3-2 & 552 & 23.8\% & 2 & 297 & 12.8\% \\
3-1-1 & 112 & 4.8\% & 3 & 284 & 12.3\% \\
2-2-1 (no majority) & 97 & 4.2\% & 4 & 332 & 14.3\% \\
 & & & 5 & 505 & 21.8\% \\
\bottomrule
\end{tabular}
\end{table}

\subsection{Discussion}
\label{sec:results-discussion}

The five judges agree on the order of the arms at the aggregate level. ESCO is first and Base is last on wins and on $\mathrm{mean@}5$, $\mathrm{mean@}10$, and $\mathrm{mean@}20$ under each judge, even though any two judges name different winners for 29.0\% to 37.3\% of individual jobs. This matches the pattern \citet{voorhees2000variations} described for human assessors, where disagreement on single items coexisted with stable system rankings. On this Portugal partition, the ESCO-augmented run, trained from released EmbeddingGemma weights on NA plus ESCO pairs, outperforms the Source MNRL baseline of \citet{semantic2026matching}.

The size of that gain is modest on the rubric scale. Against Source it amounts to 2.35 to 4.86 percentage points more Top-20 candidates rated 4 or 5 and 1.74 to 3.54 points fewer rated 1 or 2 (Table~\ref{tab:shares}). ESCO is the per-judge winner in fewer than half of the jobs for three judges, and Source or Base is the majority winner in 1,097 jobs (47.4\%). A deployment decision based on these numbers concerns the average shortlist; for a given job the ESCO list can be the weaker one.

Both fine-tuned arms score above Base, by 0.03 to 0.09 for Source and 0.14 to 0.18 for ESCO at $\mathrm{mean@}20$. Source's gain over Base on Portugal jobs indicates that the NA applicant-tracking pairs of \citet{semantic2026matching} transfer to this partition to some degree. The ESCO-augmented run then outperforms Source by a further 0.06 to 0.12 at $\mathrm{mean@}20$. After the rank correction, the ESCO lead over Source is larger at $\mathrm{mean@}5$ and $\mathrm{mean@}10$ than at $\mathrm{mean@}20$, and nDCG also separates ESCO from Source. The Top-20 lists of Source and ESCO share 5.69 candidates on average, about twice the overlap either has with Base, which is consistent with their shared NA starting data and module stack.

Section~\ref{sec:results-generator-judge} tests the GPT-5-mini generator--judge overlap directly. GPT-5-mini records the smallest ESCO win share (45.4\%) and the smallest ESCO$-$Source $\mathrm{mean@}20$ gap (0.0605 versus 0.1004--0.1189 for the other four judges). The generator--judge overlap remains, but GPT-5-mini does not show a larger ESCO lead than the other judges.

\subsection{Limitations}
\label{sec:results-limitations}

\begin{itemize}
\item \textbf{No human labels.} Relevance is an LLM score. No recruiter judged any of the 2,315 jobs, and no sample of judge scores was audited by a person, so the agreement of the rubric scores with recruiter judgment on this data is unmeasured.
\item \textbf{Judge inputs.} The prompt shows the retrieval rank of each candidate, taken from the first arm in the order Source, Base, ESCO that retrieved it. Those ranks were the pre-correction ascending-score ranks (Section~\ref{sec:method-retrieval}), so the judges saw an inverted rank label even though the reported $\mathrm{mean@}k$ and nDCG use nearest-first order. Batches are formed in Source, Base, ESCO order, so most batches hold candidates from a single arm. Both could influence scores in ways that correlate with the arm, and neither was tested with a rank-free or shuffled rerun. Section text is truncated to the limits of Table~\ref{tab:judge-fields}.
\item \textbf{Judge runs.} GPT-5-mini ran at the service's default sampling settings, and 663 of its jobs and 677 of Mistral-Large-3's needed one or two full restarts. Scores were not repeated to measure run-to-run variation for any judge. Two of the five judges come from one developer. GPT-5-mini also generated the 100,000 synthetic training pairs; Section~\ref{sec:results-generator-judge} compares that judge with the other four and finds a smaller, not larger, ESCO lead, but the overlap was not removed by a generator-free judge panel or a human audit.
\item \textbf{Differences between Source and ESCO other than synthetic pairs.} The ESCO training data also had the profile \texttt{Location:} line removed from resumes. The ESCO run took 37,518 optimizer steps against 20,715 for Source, as a result of the larger pair set at equal epochs. Source vectors come from the production index, while ESCO and Base vectors were computed for this experiment; the three containers were not compared document by document. The observed ESCO-Source difference cannot be attributed to the synthetic pairs alone.
\item \textbf{Base configuration.} Base uses the released five-module stack with task prompts, and the fine-tuned arms use a three-module stack with empty prompts. The fine-tuned-versus-Base differences therefore include this change of head and prompts together with the training.
\item \textbf{Retrieval setting.} Search is vector-only at a cut-off of 20 on one country partition. Results under the hybrid pipeline with lexical fusion, geographic filters, and business rules, at other cut-offs, or in other countries may differ. Recall could not be measured, since candidates outside the three Top-20 lists were not scored.
\item \textbf{Training record.} One run with seed 42 was made. The post-hoc correlation, classification, and Recall@$K$ values are unavailable locally. The validation set has 20,692 rows. The validation loss is computed on all of them, including non-positive submissions, and the exported model is the final step, 13,518 steps after the validation minimum.
\item \textbf{Synthetic data.} Prompt-generated texts share one section schema, so phrasing repeats across occupations, and the positives are strong by construction because resume skills are drawn from the same ESCO occupation as the job. The near-duplicate gate used TF-IDF vectors; an embedding-based screen was not run. No document-level overlap check was run between synthetic texts and the Portugal candidate container (Section~\ref{sec:method-esco}).
\item \textbf{Win rule.} Between 5 and 43 jobs per judge are assigned by arm identifier, which favors Base and then ESCO over Source.
\end{itemize}

\section{Conclusion and Future Work}
\label{sec:conclusion}

Following the Cached-MNRL recipe of \citet{semantic2026matching}, we trained EmbeddingGemma-300M from released weights on 200,099 positive job-resume pairs that combine the NA applicant-tracking positives underlying Source with ESCO-based synthetic positives, and compared that ESCO-augmented run with Base and with Source on 2,315 Portugal job descriptions. The reported run used three epochs at batch size 8 with accumulation 2, for 37,518 optimizer steps; training loss fell from 1.9041 to 0.1551, and validation loss was lowest at step 24,000. Under five LLM judges that scored every Top-20 candidate on a 1-5 rubric, and with Top-20 ranks corrected to nearest-first order, the ESCO-augmented model outperformed Source: it had the highest mean relevance at cut-offs 5, 10, and 20 and the most job-level wins for every judge. It won 1,121 jobs (48.4\%) by majority vote, against 579 for Source and 518 for Base. Its $\mathrm{mean@}20$ lead was 0.06 to 0.12 over Source and 0.14 to 0.18 over Base, and the judges agreed on the winning arm for 62.7\% to 71.0\% of jobs.

Several steps would tighten these findings. The first is a set of training ablations: the Source (iteration-3) pairs with the location filter applied, the ESCO (iteration-5) pairs at the 24,000-step checkpoint, and both data sets at a batch size large enough for chunked caching to take effect. The second is a recruiter audit of a stratified sample of judged candidates, drawn in part from the 573 jobs where no judge named ESCO and the 97 jobs with no majority. The third is a judge rerun with the retrieval rank removed from the prompt and candidates shuffled across batches, which would remove residual leakage from the pre-correction rank labels shown to the judges. Later work can then move the ESCO-versus-Source comparison into the hybrid pipeline of \citet{semantic2026matching}, extend it to other country partitions, and add mined hard negatives to training.

\section*{Data and Code Availability}
The Portugal job texts, candidate index, and applicant-tracking training pairs used in this study are proprietary staffing data and cannot be released. The public ESCO taxonomy is available from the European Commission~\citep{esco2024}. Judge prompts, the relevance rubric, hyperparameters, model identifiers, and aggregate evaluation tables are reported in the paper. Fine-tuned model weights and raw per-candidate judge outputs are not released with this preprint.

\section*{Acknowledgements}
Portions of this manuscript were drafted or edited with assistance from generative AI language tools. All authors reviewed the content and take full responsibility for the paper, including any errors. Generative AI tools are not authors of this work. Large language models used as relevance judges are part of the experimental protocol and are named in Section~\ref{sec:method-judges}.

\bibliographystyle{unsrtnat}
\bibliography{references,references_esco_additions}

\end{document}